\documentclass[11pt]{article}
\usepackage{acl}

\usepackage{times}
\usepackage{latexsym}
\usepackage[T1]{fontenc}
\usepackage[utf8]{inputenc}
\usepackage{microtype}
\usepackage{amsmath,amssymb}
\usepackage{graphicx}
\usepackage{booktabs}
\usepackage{array}
\usepackage{xurl}

\graphicspath{{figs/}}
\newcolumntype{L}[1]{>{\raggedright\arraybackslash}p{#1}}

\newcommand{\bos}{\textsc{bos}}
\newcommand{\docstart}{\textsc{docstart}}
\newcommand{\bostok}{\ensuremath{\langle\text{s}\rangle}}
\newcommand{\sref}{s_{\mathrm{ref}}}
\newcommand{\sctx}{s_{\mathrm{ctx}}}

\newcommand{\censusrows}{%
Pythia-160M & transf. & Pile & 300B & 4.35 & 11.03 & 6.68 & 15.62 & 14.37 & \textbf{65.11} & $+$49.49 & U+610F (.06) \\
Pythia-410M & transf. & Pile & 300B & 3.81 & 11.19 & 7.37 & 15.62 & 12.74 & 14.30 & $-$1.32 & `,' (.03) \\
Pythia-1.4B & transf. & Pile & 300B & 3.42 & 11.30 & 7.88 & 15.62 & 11.97 & 13.42 & $-$2.20 & `\textbackslash n' (.02) \\
\addlinespace[2pt]
Mamba-130M & SSM & Pile & 300B & 4.09 & 11.10 & 7.01 & 15.62 & \textbf{23.52} & \textbf{24.73} & $+$9.11 & `Q' (.13) \\
Mamba-370M & SSM & Pile & 300B & 3.64 & 11.22 & 7.58 & 15.62 & \textbf{20.01} & \textbf{19.93} & $+$4.31 & `Q' (.15) \\
Mamba-790M & SSM & Pile & 300B & 3.40 & 11.30 & 7.90 & 15.62 & \textbf{21.56} & \textbf{20.69} & $+$5.07 & `Q' (.11) \\
Mamba-1.4B & SSM & Pile & 300B & 3.28 & 11.36 & 8.08 & 15.62 & \textbf{20.59} & \textbf{19.92} & $+$4.30 & `Q' (.13) \\
\addlinespace[2pt]
RWKV4-169M & RNN & Pile & 332B & 4.28 & 11.08 & 6.80 & 15.62 & \textbf{20.64} & \textbf{20.43} & $+$4.81 & `Q' (.13) \\
RWKV4-430M & RNN & Pile & 333B & 3.81 & 11.23 & 7.42 & 15.62 & \textbf{20.77} & \textbf{20.64} & $+$5.03 & `Q' (.14) \\
RWKV4-1.5B & RNN & Pile & 332B & 3.39 & 11.32 & 7.93 & 15.62 & \textbf{20.22} & \textbf{20.26} & $+$4.64 & `Q' (.15) \\
\addlinespace[2pt]
SmolLM2-135M & transf. & mixture & 2T & 3.38 & 11.07 & 7.69 & 15.58 & \textbf{20.53} & \textbf{16.84} & $+$1.26 & `The' (.03) \\
SmolLM2-360M & transf. & mixture & 4T & 3.03 & 11.19 & 8.17 & 15.58 & \textbf{19.73} & \textbf{18.36} & $+$2.77 & `\textbackslash n' (.04) \\
SmolLM2-1.7B & transf. & mixture & 11T & 2.31 & 11.37 & 9.06 & 15.58 & \textbf{20.43} & \textbf{27.81} & $+$12.22 & $\langle$eot$\rangle$ (.998) \\
\addlinespace[2pt]
TinyLlama v1 & transf. & SlimPj+SC & 3T & 2.89 & 11.11 & 8.22 & 14.97 & 12.47 & \textbf{17.50} & $+$2.54 & U+30E5 (.07) \\
TinyLlama v1.1 & transf. & SlimPj & 2T & 2.82 & 11.17 & 8.35 & 14.97 & 11.69 & 14.37 & $-$0.60 & `amed' (.10) \\
}
\newcommand{\stabilityrows}{%
Pythia-14M, 10 from step 131k & 0.085 & 0.007 & 0.004 \\
Pythia-70M, 10 from step 131k & 2.689 & 0.019 & 0.011 \\
Pythia-160M, 10 from step 131k & 4.569 & 0.018 & 0.026 \\
Pythia-410M, 10 from step 131k & 0.390 & 0.009 & 0.008 \\
TinyLlama v1, 54 past 1T & 6.433 & 0.018 & 0.040 \\
TinyLlama v1.1, 13 past 1T & 1.805 & 0.022 & 0.043 \\
}
\newcommand{\corpusrowsM}{%
random draw & 3{,}600 & $\leq 0.07$ & \\
without History & 3{,}600 & $+0.00$ to $+0.10$ & 0.02 \\
without Music & 3{,}600 & $+0.05$ to $+0.16$ & 0.04 \\
without Ocean & 3{,}600 & $+0.34$ to $+0.44$ & 0.04 \\
one article only & 1{,}800 & $+0.15$ to $+0.87$ & 0.11 \\
next 1,800 tokens & 5{,}400 & $+0.24$ to $+0.29$ & 0.02 \\
twice the tokens & 10{,}800 & $-0.06$ to $+0.01$ & 0.01 \\
other topics & $\geq$ 5{,}875 & $+0.05$ to $+0.56$ & \\
}
\newcommand{\corpusrowsA}{%
500 & 0.66 & 0.10 & 0.78 \\
1{,}000 & 0.43 & 0.08 & 0.54 \\
1{,}800 & 0.23 & 0.04 & 0.31 \\
2{,}700 & 0.13 & 0.02 & 0.18 \\
3{,}600 & 0.07 & 0.02 & 0.11 \\
4{,}500 & 0.03 & 0.01 & 0.06 \\
}
\newcommand{\corpusrowsC}{%
leave out History of mathematics & 3{,}600 & $+0.02$ & 0.02 & yes \\
leave out Music & 3{,}600 & $+0.08$ & 0.04 & yes \\
leave out Ocean & 3{,}600 & $+0.38$ & 0.04 & yes \\
one document only (three) & 1{,}800 & $+0.25$ to $+0.64$ & $\leq 0.11$ & yes \\
second window & 5{,}400 & $+0.27$ & 0.02 & yes \\
both windows & 10{,}800 & $0.00$ & 0.01 & yes \\
first 400 positions of each & 1{,}200 & $+0.48$ & 0.05 & yes \\
first 100 positions of each & 300 & $+0.96$ & 0.26 & yes \\
}
\newcommand{\nullcensusrowsA}{%
1 & \citet{brown2020language_arxiv} & Multiple-choice scoring & CUE & No \\
2 & \citet{holtzman2021surface} & Multiple-choice scoring & CUE & Yes \\
3 & \citet{gao2021multiple} & Evaluation harness & not specified & No \\
4 & \citet{min2022noisy} & Few-shot classification & CFS & No \\
5 & \citet{wiegreffe2023increasing} & Multiple-choice scoring & CUE & Partly \\
6 & \citet{biderman2024lessons} & Evaluation harness & EMP, BND or CUE & No \\
7 & \citet{gao2024language} & Evaluation harness (code) & BND & No \\
8 & \citet{gu2025olmes} & Evaluation standard & CUE & Partly \\
9 & \citet{liang2023holistic} & Evaluation harness (code) & CUE & No \\
10 & \citet{zhao2021calibrate} & In-context calibration & CFS + EMP & Partly \\
11 & \citet{liusie2023mitigating} & Zero-shot classification & EMP & Partly \\
12 & \citet{ma2023fairness} & Prompt selection & CFS + EMP & No \\
13 & \citet{fei2023mitigating} & In-context calibration & AVG-G & Yes \\
14 & \citet{jiang2023generative} & In-context calibration & AVG-G & Yes \\
15 & \citet{zhou2024batch} & In-context calibration & AVG-R & Yes \\
16 & \citet{reif2024beyond} & Label-bias evaluation & AVG-R & Yes \\
17 & \citet{cho2025token} & In-context calibration & ALT & No \\
18 & \citet{wang2025beyond} & In-context calibration & AVG-G & No \\
19 & \citet{tan2025surprise} & In-context calibration & CFS + EMP & No \\
20 & \citet{sanzguerrero2025mitigating} & Calibration & CFS + EMP & No \\
21 & \citet{gundem2025boosting} & In-context calibration & ALT & No \\
22 & \citet{sorensen2022information} & Prompt selection & AVG-R & n.a. \\
23 & \citet{ethayarajh2022pvi} & Dataset difficulty & FT + EMP & Partly \\
24 & \citet{lu2023incontext} & Dataset difficulty & EMP & Partly \\
25 & \citet{lin2023selective} & Data selection & FT + EMP & No \\
26 & \citet{chen2023rev} & Rationale evaluation & FT + ALT & Partly \\
27 & \citet{prasad2023receval} & Reasoning evaluation & FT + EMP, ALT & Partly \\
28 & \citet{ton2025understanding} & Reasoning evaluation & FT + ALT & n.a. \\
29 & \citet{chen2025quality} & Data selection & FT + EMP & No \\
30 & \citet{sun2026does} & Data selection (vision-language) & STRIP & Yes \\
31 & \citet{li2024from} & Instruction-data selection & STRIP + CUE & No \\
32 & \citet{li2024superfiltering} & Instruction-data selection & STRIP & No \\
}
\newcommand{\nullcensusrowsB}{%
33 & \citet{fernandes2021measuring} & Context use in translation & FT & No \\
34 & \citet{fernandes2023when} & Context use in translation & FT & No \\
35 & \citet{li2023compressing} & Prompt compression & BND & Partly \\
36 & \citet{jiang2024longllmlingua} & Prompt compression & STRIP & No \\
37 & \citet{nandwani2023pointwise} & Faithfulness metric, decoding & STRIP & Partly \\
38 & \citet{vanderpoel2022mutual} & Summarization decoding & FT + BND & Partly \\
39 & \citet{whitammer2022coherence} & Generation and scoring & ALT & Yes \\
40 & \citet{li2023contrastive} & Open-ended generation & ALT & Yes \\
41 & \citet{sanchez2024stay} & Guided generation & STRIP & Partly \\
42 & \citet{shi2024trusting} & Retrieval-augmented decoding & STRIP & Partly \\
43 & \citet{xu2023contextaware} & Summarization decoding & STRIP & Partly \\
44 & \citet{sennrich2024mitigating} & Translation decoding & AVG-R & Partly \\
45 & \citet{kim2024instructive} & Instruction following & STRIP or ALT & Partly \\
46 & \citet{kim2024adaptive} & Retrieval-augmented decoding & STRIP & Partly \\
47 & \citet{wang2025adacad} & Knowledge conflict & STRIP & Yes \\
48 & \citet{leng2024mitigating} & Vision-language decoding & ALT & Yes \\
49 & \citet{favero2024multimodal} & Vision-language decoding & STRIP & Partly \\
50 & \citet{liu2024paying} & Vision-language decoding & STRIP & Partly \\
51 & \citet{fang2025grounding} & Vision-language decoding & STRIP & Partly \\
52 & \citet{carlini2021extracting} & Memorization sampling & BND & Yes \\
53 & \citet{hryszko2026randomness} & Token-distribution analysis & EMP, CFS or CUE & Partly \\
54 & \citet{shim2025measuring} & Uncertainty measurement & AVG-R & n.a. \\
55 & \citet{roh2020unigram} & Evaluation metric & ALT & No \\
56 & \citet{hfevaluate2026perplexity} & Perplexity metric (code) & BND & No \\
57 & \citet{giulianelli2021analysing} & Context informativeness & STRIP & No \\
58 & \citet{du2024context} & Context persuasion & AVG-R & n.a. \\
59 & \citet{king2026representational} & Unigram covariate & AVG-G & n.a. \\
60 & \citet{opedal2024role} & Reading-time prediction & ALT & n.a. \\
61 & \citet{meng2021internal} & Speech recognition & STRIP & Partly \\
62 & \citet{zeineldeen2021investigating} & Speech recognition & AVG-R & Yes \\
63 & \citet{ho2022classifierfree} & Diffusion guidance & FT & No \\
}

\hypersetup{pdftitle={The Baseline Is the Question: Degenerate Empty Contexts in Token-Level Information Measures for Language Models}, pdfauthor={Anton Kovalev, Raphael Anaadumba, Nazim A. Belabbaci, Mohammad Arif Ul Alam, Henriette Flore Kenne}}
\title{The Baseline Is the Question: \\ Degenerate Empty Contexts in Token-Level Information Measures for Language Models}
\author{
  \textbf{Anton Kovalev\textsuperscript{1}},
  \textbf{Raphael Anaadumba\textsuperscript{1}},
  \textbf{Nazim A.~Belabbaci\textsuperscript{2}},\\
  \textbf{Mohammad Arif Ul Alam\textsuperscript{3}},
  \textbf{Henriette Flore Kenne\textsuperscript{1}}\\[2pt]
  \textsuperscript{1}University of Massachusetts Lowell, Lowell, MA, USA\\
  \textsuperscript{2}Center for Virology and Vaccine Research, Beth Israel Deaconess Medical Center,\\
  Harvard Medical School, Boston, MA, USA\\
  \textsuperscript{3}North Carolina A\&T State University, Greensboro, NC, USA\\
  \small{\textbf{Correspondence:} \href{mailto:anton_kovalev@student.uml.edu}{anton\_kovalev@student.uml.edu}}
}
\begin{document}
\maketitle

\begin{abstract}
Many methods need to know what a language model predicts when given no context. Scoring rules based on pointwise mutual information, calibration methods, guided decoding and information measures all rely on such a term, yet it cannot be observed and must be estimated. A convenient shortcut feeds the model only its beginning-of-sequence or document-boundary token and reads off the next-token distribution. We test this shortcut with a minimal criterion. A distribution meant to carry no information should not assign a text higher surprisal than a uniform guess. The shortcut fails this test in 12 of 15 released models from three architecture families. In the worst case it gives 65.1 bits per token, against 15.6 for the uniform guess, even though the same model predicts the text well once it has context. We trace the failure in TinyLlama to padding in the training data, whereas in most other models even a boundary token that follows real text fails the test. We then validate an alternative, the average of the model's own predictions over held-out contexts, which passes in all 15 models and is stable late in training. Because its level depends on the averaging corpus, applications should report that corpus.
\end{abstract}

\section{Introduction}
\label{sec:intro}

\begin{figure}[t]
\centering
\includegraphics[width=\columnwidth]{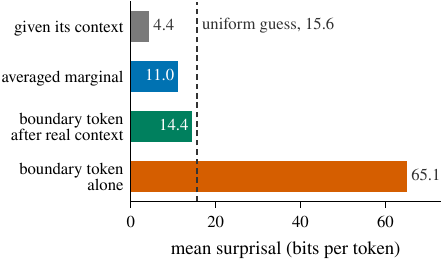}
\caption{The released final checkpoint of Pythia-160M on six held-out texts. The bars show the mean surprisal of the tokens when they are predicted from their context, and under three references that are meant to know less. The dashed line is a uniform guess over the vocabulary. The boundary token alone is meant to stand for ``no information'', yet its bar extends far beyond that line. Section~\ref{sec:method} defines the references.}
\label{fig:opening}
\end{figure}

Take the final released checkpoint of Pythia-160M \citep{biderman2023pythia} and six ordinary expository texts. If we feed the model nothing but its boundary token, read off the distribution it predicts for the next token, and score the texts under that distribution, the result is 65.1 bits per token. A uniform guess over the vocabulary would cost 15.6 bits (Figure~\ref{fig:opening}), so the distribution that is supposed to stand for ``no information'' is worse than a blind guess by almost 50 bits per token. Nothing is wrong with the model itself, because the same checkpoint predicts the tokens of the same texts at 4.4 bits each once it sees their context.

This matters because any measure of how much the context tells a model about the next token is a difference of two surprisals. The first is conditioned on the context, and causal language modeling trains it directly. The second is the surprisal of the token with no context at all, which we cannot observe and therefore have to estimate. The estimate enters the measure with full weight, yet nothing in training guarantees that a given estimate returns a sensible value.

The same term appears well beyond information measures. Scoring rules based on pointwise mutual information (PMI) divide the probability of an answer by its probability without the question \citep{brown2020language_arxiv,holtzman2021surface}. Contextual calibration estimates the bias of a model from a content-free input \citep{zhao2021calibrate}, and pointwise $\mathcal{V}$-information compares a model with a second model that sees a null input \citep{ethayarajh2022pvi}. Guided and contrastive decoding subtract a prediction that is made from a weakened input or by a weaker model \citep{li2016diversity,li2023contrastive,sanchez2024stay}. For a frozen causal model, the cheapest way to obtain the term is to feed the boundary token alone, because this costs a single forward pass and the tokenizer already designates that token for the start of a sequence.

Our question concerns measurement rather than deployment. Although a deployed model always sees some context, often a long system prompt, we need the no-context term whenever we evaluate, calibrate or compare models, because it is the zero point from which we read the effect of a context. We therefore ask three research questions.

\textbf{RQ1 (validity).} Is the boundary-token distribution a usable estimate of what a model predicts without context, and how would we know?

\textbf{RQ2 (mechanism and generality).} If it is not usable, why, and how far does the failure extend?

\textbf{RQ3 (a better reference).} Can we build the reference from quantities that training constrains, and what does the resulting measure tell us that the loss alone cannot?

We find that the boundary-token reference fails a minimal test in 12 of 15 released models, across three architecture families (Section~\ref{sec:census}). By splitting the measure into its two terms, we show that the failure lies in the reference and not in the models (Section~\ref{sec:attribution}). In TinyLlama we trace it to padding in the training data, using dated source code (Section~\ref{sec:tinyllama}). For the other models we use a control that separates two possible causes. In Pythia this control points to the input itself, a position that training rarely shows, whereas in Mamba, RWKV-4 and SmolLM2 even a boundary token that follows real text fails the test (Section~\ref{sec:docstart}). We then show that the average of the model's own predictions over held-out contexts passes the test in every model and is stable late in training (Section~\ref{sec:fix}), and that it supports statements that the loss alone cannot make (Section~\ref{sec:beyond}). Averages of this kind have precedents, which we discuss in Section~\ref{sec:practice}. We contribute the test itself, the evidence on how and why the shortcut fails, and the validation of the average as the reference of a token-level measure.

\section{Null inputs in practice}
\label{sec:practice}

In this section we describe how existing methods build their ``no context'' term, what is known about its quality, and where averaging has been used before. Table~\ref{tab:practice} lists nine representative cases, and in Appendix~\ref{app:census} we classify 63 works by the construction they use.

\begin{table*}[t]
\centering\small
\setlength{\tabcolsep}{4pt}
\renewcommand{\arraystretch}{1.12}
\begin{tabular}{@{}L{0.215\textwidth}L{0.165\textwidth}L{0.27\textwidth}L{0.295\textwidth}@{}}
\toprule
Work & Use of the term & How ``nothing'' is built & What is reported about it \\
\midrule
\citet{holtzman2021surface} & PMI answer scoring & A short premise about the task & Chosen because models are not trained to give unconditional estimates \\
lm-evaluation-harness \citep{gao2024language} & Built-in PMI option & \textbf{The boundary token alone} before the first token of each answer & Nothing. No built-in task enables the option \\
\texttt{evaluate} \citep{hfevaluate2026perplexity} & Perplexity metric & \textbf{The boundary token alone} before the first token of each text, by default & Nothing \\
\citet{li2023compressing} & Prompt compression & \textbf{The boundary token alone} before each sentence & Later units would otherwise get lower self-information \\
\citet{zhao2021calibrate} & Contextual calibration & Mean over ``N/A'', ``[MASK]'' and the empty string & The choice of content-free input matters \\
\citet{zhou2024batch} & Calibration & Mean over real unlabeled inputs & Content-free inputs can be poor estimators of the prior \\
\citet{reif2024beyond} & Calibration, 279 tasks & Leave-one-out over the demonstrations & Contextual calibration can worsen label bias in instruction-tuned models \\
\citet{ethayarajh2022pvi} & Dataset difficulty & A model fine-tuned on empty inputs. The code feeds a single space & A code comment warns that an empty string can cause problems \\
\citet{li2023contrastive} & Decoding & A smaller model on the last prompt token & The raw contrast rewards implausible tokens \\
\bottomrule
\end{tabular}
\caption{How nine methods and tools build their ``no context'' term. Widely used tools rely on the bare boundary token (bold). Where authors have examined a null input, in label space, they found it biased.}
\label{tab:practice}
\end{table*}

\paragraph{How the term is built.} Most scoring rules use a cue. \citet{brown2020language_arxiv} evaluated GPT-3 on some tasks by dividing the probability of a completion by its probability after a generic cue such as ``Answer:''. \citet{holtzman2021surface} replaced this cue with a short premise about the task and called the result domain-conditional PMI, and later evaluation standards keep a cue of this kind \citep{gu2025olmes,liang2023holistic}. The lm-evaluation-harness, by contrast, ships a PMI option that replaces the empty context with a single prefix token \citep{gao2024language}. This prefix is the beginning-of-sequence token (\bos) unless the user sets another one, or the end-of-sequence token if the model has no \bos{} token, so the first token of every answer is conditioned on the boundary token alone. The perplexity metric of the Hugging Face \texttt{evaluate} library does the same for the first token of every text \citep{hfevaluate2026perplexity}, and Selective Context does it for the first token of every sentence \citep{li2023compressing}. To extract training data, \citet{carlini2021extracting} first sampled from a prompt that held only a start-of-sequence token, but they found little diversity and moved to prompts from the web.

A few methods train their null, so that the model has seen it. Pointwise $\mathcal{V}$-information fine-tunes a null model, \citet{fernandes2021measuring} drop the context at random during training to measure how a translation model uses it, and classifier-free guidance trains the conditional and the unconditional diffusion model together \citep{ho2022classifierfree}. When \citet{sanchez2024stay} adapted this guidance to language models, they applied it to pretrained models and simply dropped the prompt. Other decoding methods subtract a prediction from an unconditional model \citep{li2016diversity}, a shortened context \citep{whitammer2022coherence}, a smaller model \citep{li2023contrastive} or an input without its retrieved passage \citep{shi2024trusting}. The idea of measuring context as a difference between an out-of-context and an in-context estimate predates most of these methods \citep{genzel2002entropy,giulianelli2021analysing}.

\paragraph{What is known about its quality.} Null inputs have been examined in label space, where several studies found them wanting. Content-free tokens can be biased toward particular labels \citep{fei2023mitigating}, they can be poor estimators of the prior \citep{zhou2024batch}, and calibrating against them can worsen label bias \citep{reif2024beyond}. Each of these studies considers a distribution over a handful of labels. In speech recognition, where the acoustic input is zeroed to obtain an internal language model, \citet{zeineldeen2021investigating} found that averages over encoder states give a better estimate than the zeroed input. For the full next-token distribution of a causal language model, authors avoid the bare null but do not test it. The task premise, the single space in the code of pointwise $\mathcal{V}$-information and the question mark of \citet{wiegreffe2023increasing} all serve this purpose. We know of no test of whether the boundary-token distribution is a valid ``no information'' reference, and of no report that it can be worse than a uniform guess.

\paragraph{Averaging has precedents.} The alternative we validate is an average over real inputs, and others have used such averages before. In label space they serve prompt selection \citep{sorensen2022information} and calibration \citep{zhou2024batch}, and \citet{du2024context} average answer distributions over sampled contexts to measure how strongly a context persuades a model. In token space, \citet{shim2025measuring} normalizes the conditional entropy of a model by the entropy of its average predictive distribution, and \citet{king2026representational} estimate a unigram distribution from averaged predictions. We therefore do not claim the average as new. What we add is the test that shows why the shortcut needs replacing, together with the evidence that the average can serve as the reference for single realized tokens.

\paragraph{Neighboring work.} Our measure is the inference-only, autoregressive counterpart of pointwise $\mathcal{V}$-information \citep{ethayarajh2022pvi}, which rests on the notion of usable information under computational constraints \citep{xu2020theory}. Work on information-theoretic probing has shown that the null model needs its own validation \citep{hewitt2019designing,pimentel2020information,voita2020information}. Psycholinguists use model surprisal as a measuring instrument \citep{hale2001probabilistic,levy2008expectation,smith2013effect,wilcox2023testing,shain2024large}, and their conclusions change with the estimator \citep{kuribayashi2021lower,oh2023why,pimentel2024compute}. Language models learn unigram frequencies early in training \citep{chang2022word,belrose2024neural} and store them in identifiable parts of the network \citep{kobayashi2023transformer,stolfo2024confidence}, whereas we estimate the unigram expectation of a model from its behavior.

\section{Measure, references and test}
\label{sec:method}

\paragraph{The measure.} For an autoregressive model $p_\theta$ and a token sequence $x = (x_1, \dots, x_T)$, we write the contextual surprisal of the realized token $x_t$ as $\sctx(t) = -\log_2 p_\theta(x_t \mid x_{<t})$ and its surprisal under a reference distribution $q$ as $\sref(t) = -\log_2 q(x_t)$. \emph{Contextual information gain} (CIG) is the difference
\begin{equation}
g(t) = \sref(t) - \sctx(t) = \log_2 \frac{p_\theta(x_t \mid x_{<t})}{q(x_t)}
\label{eq:cig}
\end{equation}
in bits. We compute both terms on fixed held-out texts, which we call \emph{probes}, in one inference pass that scores every realized token under its true prefix. Averaged over a probe, the context term is the log-loss of the model on that text. Everything that the measure adds to the loss therefore enters through $q$, and so does every way in which the measure can fail.

\paragraph{Four references.} We study four choices of $q$.

The \emph{uniform} reference assigns $1/V$ to each of the $V$ tokens of the vocabulary. It carries no information about the text, and we use it as the ceiling of the test below.

\bos{} is $p_\theta(\cdot \mid b)$, where the boundary token $b$ of the model is the entire input. Two things can go wrong with this reference. First, even a perfect estimate of what follows a boundary token describes how documents start, which differs from what is common in running text. We call this the \emph{category error}. Second, training rarely shows the model a boundary token alone at position zero. When documents are joined by a separator and the stream is cut into windows, a window opens with the separator only if a document boundary happens to fall on a window boundary. The model then has to generalize to an input that it has hardly seen, which we call \emph{extrapolation}.

\docstart{} is $\frac{1}{N}\sum_i p_\theta(\cdot \mid c_i, b)$, where real contexts $c_i$ precede the boundary token. Because separator-packed training shows the token in this form, we use \docstart{} as a control that keeps the category error and removes the extrapolation.

The \emph{averaged marginal} is the mean of the next-token distributions of the model over $N$ real contexts,
\begin{equation}
\bar q(\cdot) = \frac{1}{N}\sum_{i=1}^{N} p_\theta(\cdot \mid c_i).
\label{eq:marginal}
\end{equation}
As contexts we use all prefix positions of held-out documents that are disjoint from the probes. With $q = \bar q$, Eq.~\ref{eq:cig} becomes a pointwise mutual information, taken under the model, of a token and its context. Its expectation under the model is the mutual information between a token and its left context, which is the one-step case of the predictive information of \citet{bialek2001predictability} and \citet{crutchfield2003regularities}.

\paragraph{What training constrains.} Training constrains the two terms of Eq.~\ref{eq:cig} very differently. It constrains the context term directly, because a held-out log score is strictly proper and can improve only through better prediction. It also constrains the averaged marginal, which is built from the same conditional distributions, so that distorting the average would cost held-out loss. By contrast, training does not constrain the \bos{} reference, which queries the model at an input that training rarely or never shows. That reference can therefore take any value, and in Section~\ref{sec:tinyllama} we describe a case in which an unrelated detail of data preparation set it.

\paragraph{The breach test.} A reference that claims to represent no information has a ceiling, which is the uniform distribution with $\log_2 V$ bits. We call a reference \emph{anti-informative} on a probe when its mean surprisal exceeds that ceiling,
\begin{equation}
\overline{\sref} > \log_2 V ,
\label{eq:breach}
\end{equation}
and we then say that the reference \emph{breaches}. Both sides come from the same model, tokenizer and text, so we can apply the test to any model without a new corpus or threshold. Passing it is necessary for a valid reference but not sufficient. Because bits per token cannot be compared across tokenizers, we use bits per byte wherever we compare magnitudes across them.

\section{Setup}
\label{sec:setup}

\paragraph{Models.} We measure fifteen released models from three architecture families, with training budgets from 300B to 11T tokens (Table~\ref{tab:census}). Pythia \citep{biderman2023pythia}, Mamba \citep{gu2023mamba} and RWKV-4 \citep{peng2023rwkv} were trained on the Pile \citep{gao2020pile} and share the GPT-NeoX tokenizer \citep{black2022neox}, and our Pythia models are the deduplicated releases. SmolLM2 \citep{allal2025smollm2} was trained on a mixture that includes FineWeb-Edu \citep{penedo2024fineweb}, DCLM and The Stack, while TinyLlama \citep{zhang2024tinyllama} was trained on SlimPajama \citep{soboleva2023slimpajama}, mixed with code data in version~1. We also follow 149 checkpoints of TinyLlama v1, and we use a learning-curve experiment that covers Pythia models from 14M to 1.4B parameters. We train no models ourselves.

\paragraph{Texts.} Our probes are six expository Wikipedia articles, on three topics in two registers each, which we score on up to 1,800 tokens. For the averaged marginal we use every prefix position of the first 1,800 tokens of three other articles, which gives $N = 5{,}400$ contexts. Wikipedia is part of the Pile. This is acceptable for a diagnostic of what a model expects, but a use for data curation would have to revisit it.

\paragraph{Protocol.} We take all measurements in single forward passes in 32-bit floating point, and we inject no special token into the probe text. Four independently written model adapters reproduced one fixed anchor measurement bit for bit. We wrote down our predictions before each run, and we report the ones that failed. Appendix~\ref{app:protocol} gives the details.

\section{Results}
\label{sec:results}

\subsection{The boundary token fails the test in 12 of 15 models}
\label{sec:census}

\begin{table*}[t]
\centering\footnotesize
\setlength{\tabcolsep}{2.2pt}
\begin{tabular}{@{}lllrrrrrrrrl@{}}
\toprule
 & & & & context & averaged & & & \multicolumn{2}{c}{boundary token} & excess & most likely \\
\cmidrule(lr){9-10}
model & family & corpus & tokens & term & marginal & CIG & $\log_2 V$ & \docstart & \bos & of \bos & token after \bos{} ($p$) \\
\midrule
\censusrows
\bottomrule
\end{tabular}
\caption{All references on the final checkpoints of the fifteen models, as means over six probes in bits per token. Bold values exceed the uniform ceiling $\log_2 V$. The excess is the \bos{} reference minus that ceiling, and its sign is the same on all six probes in every model. CIG is the averaged marginal minus the context term. Bits per token can be compared only within a tokenizer family, and the ten models from Pythia to RWKV-4 form one. SlimPj is SlimPajama and SC is StarCoder data.}
\label{tab:census}
\end{table*}

Twelve of the fifteen final checkpoints breach, and each of them does so on all six probes (Table~\ref{tab:census}). The excess over the ceiling ranges from 1.3 to 49.5 bits per token. When we express the excess per byte so that the tokenizers can be compared, the same twelve models breach (Figure~\ref{fig:perbyte}, Appendix~\ref{app:figs}).

The failure does not depend on attention. Mamba is a state-space model and RWKV-4 is a recurrent network, and neither uses attention or positional embeddings. Although both were trained on the Pile with the tokenizer of Pythia, they breach at every size, including sizes at which Pythia passes. Three models pass the test, namely Pythia-410M, Pythia-1.4B and TinyLlama v1.1, but we find no single property in the table that separates them from the models that fail. Scale does not remove the failure either, since the largest SmolLM2 model has the best context term in the table and yet the second-worst boundary reference.

\subsection{The failure lies in the reference, not in the model}
\label{sec:attribution}

\begin{figure}[t]
\centering
\includegraphics[width=\columnwidth]{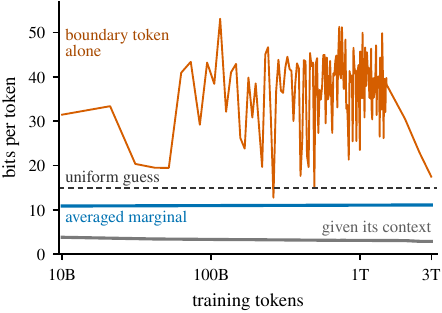}
\caption{Both terms of the measure over the 149 checkpoints of TinyLlama v1, as means over six probes. The boundary token alone gives a reference that swings by tens of bits. The averaged marginal and the context term are smooth.}
\label{fig:trajectory}
\end{figure}

Because CIG is a difference of two terms, we can attribute any movement of the measure to one of them. In Figure~\ref{fig:trajectory} we follow both terms over the training of TinyLlama v1. The surprisal of the texts given their context falls slowly and smoothly, and the averaged marginal stays flat. The \bos{} reference, by contrast, jumps by whole bits between neighboring checkpoints and breaches at 148 of 149 of them. When we compute CIG against the \bos{} reference, the measure follows its own reference almost exactly ($r = +0.9999$) and is nearly unrelated to the context term ($r = -0.16$). A reader of that curve would be looking at noise in the reference.

\begin{table}[t]
\centering\small
\setlength{\tabcolsep}{3.5pt}
\begin{tabular}{@{}lccc@{}}
\toprule
model and checkpoints & \bos & marginal & context \\
\midrule
\stabilityrows
\bottomrule
\end{tabular}
\caption{Standard deviation of each term over late checkpoints, in bits per token. Each checkpoint contributes the mean over six probes.}
\label{tab:stability}
\end{table}

We find the same pattern in all six runs for which we have ten or more late checkpoints (Table~\ref{tab:stability}). The averaged marginal varies about as little as the context term, whereas the \bos{} reference varies 12 to 361 times more than the marginal.

The entropy of the reference does not reveal the problem. At the final checkpoint of Pythia-160M, the distribution after the boundary token has an unremarkable entropy of 8.2 bits, while its mass sits on tokens that have nothing to do with the text. Entropy tells us how wide a guess is, but only the surprisal of the realized tokens tells us whether the guess is right.

This failure fits what is known about the first position of a sequence. Initial tokens act as attention sinks \citep{xiao2024efficient}, and starting and delimiter tokens carry massive activations that hardly depend on the input \citep{sun2024massive}. When we build an empty-context reference, this special position is the entire input.

\subsection{In TinyLlama the boundary token was padding}
\label{sec:tinyllama}

We can trace the failure of TinyLlama v1 \citep{zhang2024tinyllama} to the source code of its data pipeline. The model itself gives us the first clue. On 145 of the 149 checkpoints, the most likely token after the boundary token \bostok{} is \bostok{} itself, usually with a probability close to 1, so all real tokens share the small remaining mass. Because training never constrains the size of that remainder, the \bos{} reference rises and falls with it (Figure~\ref{fig:selfloop}, Appendix~\ref{app:figs}).

In the code we find where such a loop comes from. The dataset builder of the public pipeline fills each chunk of packed data with \bostok{} before it writes documents into the chunk. Until commit \texttt{0da1d7a}, the preparation script also saved the last, partly filled chunk of every worker \citep{tinyllama2023code}, and each of those chunks ends in a long run of \bostok{} tokens. The commit, dated November 5, 2023, stops saving them, and its comment explains that this avoids a ``meaningless corpus filled with bos\_ids''. A user had raised the problem in a public issue two days earlier \citep{larrylawl2023why}.

The dates also give us a control, because the data of version~1 had been prepared before the fix, whereas version~1.1 was trained later. Version~1.1 passes the test. After \bostok{} it predicts a broad distribution whose most likely token has a probability of 0.10, and the loop is gone.

We cannot tell from the repository which special tokens the documents themselves carried, because the default settings of the tokenizer call changed three times in the autumn of 2023. Our measurement nevertheless settles the point that matters here. Runs of padding produce a probability close to 1 for \bostok{} after \bostok{}, whereas a \bostok{} at the start of every document would not. We conclude that in the training data of version~1, \bostok{} was mostly followed by itself. Nothing in the tokenizer metadata says so, which is why we recommend a behavioral test.

We cannot name a cause for the other failures with the same confidence. The smallest Pythia model of the learning-curve experiment, with 14M parameters, exceeds the ceiling by 4 to 6 bits from step 4,000 on, even though the size of its logits stays constant. Pythia-70M and Pythia-160M, by contrast, develop late spikes that coincide with a strong growth of their logits, and the final checkpoint of Pythia-160M has the largest value that we measured. We report this link as a correlation. All seven Mamba and RWKV-4 models put their largest probability after the boundary token on the same token, `Q'. SmolLM2-1.7B shows the same self-loop as TinyLlama v1, with a probability of 0.998, but its two smaller siblings do not. We have no explanation for either observation.

\subsection{A control separates two causes in Pythia and TinyLlama, but not elsewhere}
\label{sec:docstart}

In Section~\ref{sec:method} we named two possible causes, the category error and extrapolation, and we designed the control \docstart{} before the measurements to tell them apart. The step from \bos{} to \docstart{} changes two things at once, since it adds a real context and thereby moves the boundary token away from position zero. We therefore compare all four references. The averaged marginal has real context and no boundary token, \docstart{} has both, \bos{} has only the boundary token, and the uniform guess has neither. If \docstart{} lands between the marginal and the uniform guess, then adding a boundary token to real context costs little, and the additional failure of \bos{} comes from removing the context. If \docstart{} lands beyond the uniform guess as well, the category error alone may be enough to break the reference. We use \docstart{} only as a control and do not read its position as a degree of knowledge.

\begin{figure}[t]
\centering
\includegraphics[width=\columnwidth]{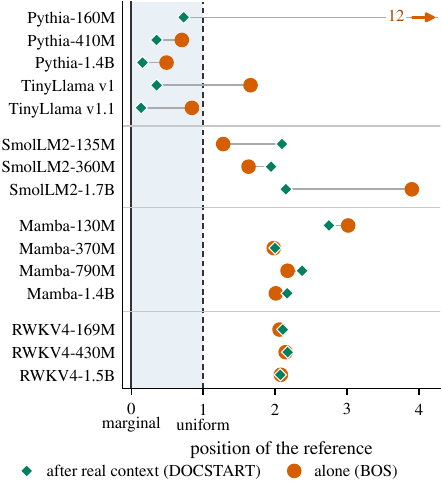}
\caption{Where the two boundary-token references land in the fifteen models. The scale is set for each model, with its own averaged marginal at 0 and the uniform guess at 1. Beyond 1 a reference is worse than a uniform guess. The \bos{} position of Pythia-160M is off the scale, at about 12.}
\label{fig:positions}
\end{figure}

The outcome differs between families (Figure~\ref{fig:positions}). In Pythia and TinyLlama, \docstart{} stays below the uniform guess in every model, which means that the category error is real but bounded and that extrapolation accounts for the rest of the \bos{} failure. In Mamba, RWKV-4 and SmolLM2, \docstart{} lands above the uniform guess in every model, so real context does not repair the reference and we cannot separate the two causes. We had not predicted this result. For the two recurrent families, a natural reading is that the boundary token does not reset the state, while for SmolLM2 the mechanism remains open.

We conclude that no variant of the boundary token is a usable reference in every family. What a model predicts after a boundary token depends on how its training data were packed, a design choice that is usually discussed for other reasons \citep{krell2021efficient,ding2024fewer,zhao2024analysing,shi2024incontext}. Some pipelines mask attention across document boundaries, although the effect of the mask was reported as limited at scale \citep{grattafiori2024llama3}. For a boundary-token reference, the same choice decides whether the token stands for the start of a document, for padding, or for an input that the model has hardly seen.

\subsection{The averaged marginal passes the test in every model}
\label{sec:fix}

The averaged marginal of Eq.~\ref{eq:marginal} lies well below the ceiling in all fifteen models, between 11.03 and 11.37 bits per token (Table~\ref{tab:census}). It is also stable late in training. Across the 54 checkpoints of TinyLlama v1 past one trillion tokens, its standard deviation is 0.02 bits, whereas that of the \bos{} reference is above 6 bits (Table~\ref{tab:stability}). This stability is what we would expect, because the average is built from the conditional distributions that training constrains.

The average does depend on the documents over which we take it. We measured this dependence on six models (Table~\ref{tab:corpusmain}), and three findings matter in practice.

\begin{table}[t]
\centering\footnotesize
\setlength{\tabcolsep}{2.2pt}
\begin{tabular}{@{}lrll@{}}
\toprule
 & & \multicolumn{2}{c}{shift of the reference} \\
\cmidrule(l){3-4}
averaging corpus & contexts & six models & model-specific \\
\midrule
\corpusrowsM
\bottomrule
\end{tabular}
\caption{How the averaged marginal moves when the averaging corpus changes, in bits per token, relative to the 5,400 contexts used in this paper. History, Music and Ocean are the three articles of that corpus, and ``next 1,800 tokens'' replaces the first window of each article by the second. The third column gives the range over six models. The last column gives the largest part of the shift that is not common to the four models that share a tokenizer, where we computed it. Appendix~\ref{app:corpus} gives the details.}
\label{tab:corpusmain}
\end{table}

First, the estimate converges with the number of contexts, and two thirds of the contexts, drawn at random, already give the same reference to within 0.07 bits. Second, the choice of documents matters more than their number. When we leave out the article on the ocean, the reference shifts by about 0.4 bits, and a corpus on other topics can shift it by more than half a bit. Third, the shift is almost the same for the four models that share a tokenizer. The part that is specific to one of them stays at or below 0.04 bits for corpora of 3,600 contexts or more, and their order did not change under any of the ten corpora we tried.

Measurements against different corpora are therefore not on one scale, but we can compare models that share a tokenizer and are measured against the same corpus, down to differences of about 0.05 bits.

\subsection{What the measure adds to the loss}
\label{sec:beyond}

With a fixed reference, a change in CIG is exactly a change in the loss, so the measure adds information only where the reference moves or differs. We find such differences between models, between texts and early in training.

\paragraph{Between models.} Ten of our models share a corpus and a tokenizer (Table~\ref{tab:census}). CIG orders them exactly as the loss does, so it adds nothing to a ranking, but it does change the distances. Larger models gain more from context, and they also assign the tokens of the text a lower probability when the context is averaged out. The loss reports only the net effect of the two. Between neighbors of the same family, the rise of the reference term supplies 18 to 32\% of the distance in CIG.

\paragraph{Between texts.} The reference separates texts that the loss treats as equal. For Pythia-1.4B, the more complex articles on climate and on electricity have nearly the same contextual surprisal, 3.46 and 3.52 bits per token, yet their CIG is 7.50 and 8.43. The words of the electricity article are rarer for the model, so the model draws almost one bit per token more from the context to reach the same loss.

\begin{figure}[t]
\centering
\includegraphics[width=\columnwidth]{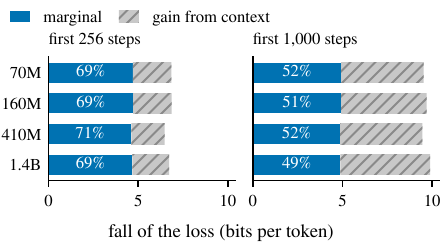}
\caption{The fall of the loss on the six probes early in the training of four Pythia models, split into the fall of the averaged marginal and the gain from context. The percentages give the share of the marginal.}
\label{fig:early}
\end{figure}

\paragraph{Early in training.} Late in training the reference has converged, and CIG tracks the loss. Over the checkpoints of TinyLlama v1, the correlation between the two is $r = -0.996$. Early in training the reference still moves, so we can use the two terms to separate two effects that the loss adds up (Figure~\ref{fig:early}). In the first 256 steps of four Pythia models, about two thirds of the fall in loss comes from the model learning which tokens are frequent, and after 1,000 steps this share is about half. Earlier work established that language models learn unigram statistics first \citep{chang2022word,belrose2024neural}. Our decomposition adds the size of the effect in bits for a given model and text. These numbers describe four models on six probes, and we do not read them as a general law of training.

In Appendix~\ref{app:exploratory} we report exploratory analyses of how the two terms vary together across texts.

\section{Recommendations}
\label{sec:recommendations}

Our results lead to three recommendations. First, run the breach test before using any null input, since it needs only one forward pass for the null input and one for the text. Second, where a causal language model needs a no-context reference, prefer the average of its own predictions over real contexts to a boundary token. This average costs one pass over a few documents, and the result is a single vector of probabilities that can be stored and shared. Third, report the averaging corpus with every number, because the level of the reference depends on it. In our setting, 3,600 contexts from all three documents were enough, but we do not offer this as a minimum for other settings.

We can also see from the formula where a failing reference enters PMI scoring. When the null is a boundary token, the score of an answer contains the surprisal of its first token under that reference. The scores of two answers that begin with different tokens therefore differ in part by whatever the reference assigns to these two tokens, and in a model that breaches, this difference need not reflect how common the tokens are. The breach test shows whether a model has this problem before anyone runs a benchmark. How often the problem changes a ranking is an empirical question that we leave open.

\section{Conclusion}
\label{sec:conclusion}

We asked a released model what it expects with no context, and its answer was worse than a blind guess. The boundary-token estimate fails a minimal test in 12 of 15 released models, and the reason differs between families. In TinyLlama v1 we traced the failure to a data-packing artifact, in which the boundary token served as padding. In Pythia the boundary token alone is an input that training rarely shows, and the prediction for it drifts. In Mamba, RWKV-4 and SmolLM2 the mechanism remains open, and adding real context does not repair the reference. In every case we query a quantity that training does not constrain.

The average of the model's own predictions over held-out contexts passes the test in every model we measured, is stable late in training, and makes the measure a pointwise mutual information. Its level depends on the averaging corpus, but we can measure that dependence, and it is nearly the same for models that share a tokenizer. Any method that needs a no-context prediction has to construct one, and we recommend that its authors test that construction and report how they built it.

\section*{Limitations}

\paragraph{Texts.} Our probes are six English expository articles. Every breach verdict is the same on all six, but claims about other languages, registers or domains would need new measurements. Because a correlation over six probes has a standard error of about 0.5, we interpret such correlations only as a trend over fifteen models (Appendix~\ref{app:exploratory}).

\paragraph{Reference corpus.} Our averaged marginal rests on three documents. We quantify the dependence on these documents for six models in Appendix~\ref{app:corpus}, but we did not test corpora from other domains or in other languages.

\paragraph{Models.} All models are public checkpoints of at most 1.7B parameters, and we did not measure larger or instruction-tuned models. The RWKV-4 models were trained with contexts of 1,024 tokens, whereas we scored them on up to 1,800. This affects their context term and their averaged marginal but not the \bos{} reference, which uses a single token.

\paragraph{Mechanisms.} We established the cause of the failure only for TinyLlama. The link between logit growth and the failure in Pythia is a correlation, and we cannot explain the shared top token of Mamba and RWKV-4 or the failure of the conditioned boundary token in three families.

\paragraph{Impact on applications.} We document how existing methods build their null term, but we did not measure how often a boundary-token null changes a downstream result. We see this measurement as the natural next step.

\section*{Acknowledgments}

We thank Namrata Shivagunde, a Ph.D. researcher in Computer Science at the University of Massachusetts Lowell. We used AI assistants, mainly Claude (Anthropic), throughout this work for analysis design, coding, literature search, reference checking, drafting and editing, and we take full responsibility for the content.

\bibliography{refs}

\appendix
\section{Code and data}
\label{app:artifacts}

We will release our code and data with the published version of this paper. The data archive contains the probe texts and the reference texts, one table of measurements per model family under a fixed schema of 51 columns, the tables derived from them, a digest of the learning-curve experiment, and checksums of all files. The code archive contains the implementation of the measure with its self-tests, the measurement notebooks for each model family, the notebooks behind Section~\ref{sec:beyond} and Appendix~\ref{app:corpus}, the scripts that regenerate our tables and figures from the data archive, and a script that recomputes the anchor values of Appendix~\ref{app:protocol}. All models and checkpoints that we use are public downloads.

Our six probes are Wikipedia articles on evolution, electricity and climate, each in a more complex and a more accessible register. As reference documents we use the articles on the history of mathematics, the ocean and music, which are disjoint from the probes by title and by text. Five probes reach the budget of 1,800 tokens under every tokenizer. The accessible article on climate is shorter, with 475 tokens under the GPT-NeoX and SmolLM2 tokenizers and 526 under the Llama~2 tokenizer.

\section{Protocol and integrity checks}
\label{app:protocol}

We store all measurements in one schema that we fixed in advance. For each model we verify that no special token is injected into the probe text, and for the recurrent families we check that repeated calls give bit-identical results, so that no state leaks between calls. For the \docstart{} reference we average over 512 windows of 128 tokens of real context.

Our anchor measurement is Pythia-160M at step 143,000 on the six probes. It gives a context term of 4.3547, an averaged marginal of 11.0326, a CIG of 6.6778 and a uniform ceiling of 15.6184 bits, and the entropy of the averaged marginal is 10.0934 bits. Four independently written model adapters reproduced these values bit for bit. Because the adapters share the code of the measure by design, this agreement validates the adapters but not the arithmetic of the measure. We test the arithmetic separately, with self-tests on synthetic distributions that have known answers, and these precede every measurement. In addition, assertions check the validity flags, the counts of zero probabilities, the 32-bit data type, the absence of non-finite values, and the identity between CIG under the uniform reference and the shifted loss.

\section{How the reference depends on the averaging corpus}
\label{app:corpus}

In this appendix we give the details behind Table~\ref{tab:corpusmain}. We use six final checkpoints that span the families, namely Pythia-160M, Pythia-1.4B, Mamba-370M, RWKV4-430M, TinyLlama v1 and SmolLM2-360M. In one forward pass over the documents we store, at every position, the probability that the model gives to every token of the six probes, so that each variant below is a new average of these stored probabilities. Because the context term does not depend on the reference corpus, a shift of the reference is the same shift of CIG.

\paragraph{Number of contexts.} In Table~\ref{tab:corpus}a we give the mean shift of the reference for random subsets of the 5,400 contexts, each as the worst case over the six models. A small corpus makes the tokens look too rare, because an average of fewer distributions leaves more of them with little probability. This bias decays with the number of contexts, to 0.07 bits at 3,600 and 0.03 bits at 4,500. When we add a second window of 1,800 tokens from each document, for 10,800 contexts in total, the reference moves by at most 0.06 bits in any model.

\paragraph{Choice of documents.} The composition of the corpus matters more than its size (Table~\ref{tab:corpusmain}). The reference moves by up to 0.44 bits when we leave out one of the three documents, and by up to 0.87 bits when we use only one. For the row on other topics, we build the reference from the probe articles of the two topics that are not scored, which gives 5,875 to 7,200 contexts depending on the tokenizer and the topic.

\paragraph{Comparisons between models.} A comparison survives a change of corpus if the shift is the same for all models that we compare. In Table~\ref{tab:corpus}b we split the shift into a common part and the largest deviation of a single model, for the four models that share a tokenizer. The smallest distance in CIG between two of them is 0.16 bits. For every variant with at least 3,600 contexts the model-specific part is at most 0.04 bits, but it reaches 0.11 bits for single documents and 0.26 bits for a corpus of 300 contexts. The order of the four models is the same under all ten variants. For this reason we treat models closer than about 0.05 bits as not ordered, and we recommend reporting the corpus.

\begin{table*}[t]
\centering\footnotesize
\begin{tabular}[t]{@{}rccc@{}}
\toprule
\multicolumn{4}{@{}l}{(a) Random subsets, worst case over six models} \\
\midrule
contexts & mean shift & SD of draws & worst probe \\
\midrule
\corpusrowsA
\bottomrule
\end{tabular}

\vspace{1.2ex}
\begin{tabular}[t]{@{}lrccc@{}}
\toprule
\multicolumn{5}{@{}l}{(b) Four models that share a tokenizer} \\
\midrule
variant & contexts & common & model-specific & same order \\
\midrule
\corpusrowsC
\bottomrule
\end{tabular}
\caption{Dependence of the averaged marginal on the averaging corpus, in bits per token. Shifts are relative to the reference over all 5,400 contexts. Part (a) uses 20 random draws per size. Part (b) splits each shift into the part that is common to the four models and the largest deviation of a single model.}
\label{tab:corpus}
\end{table*}

\section{Exploratory analyses across texts}
\label{app:exploratory}

The analyses of this appendix rest on six probes per model, or on nine in one case, and we treat them as exploratory.

\begin{figure*}[t]
\centering
\includegraphics[width=\textwidth]{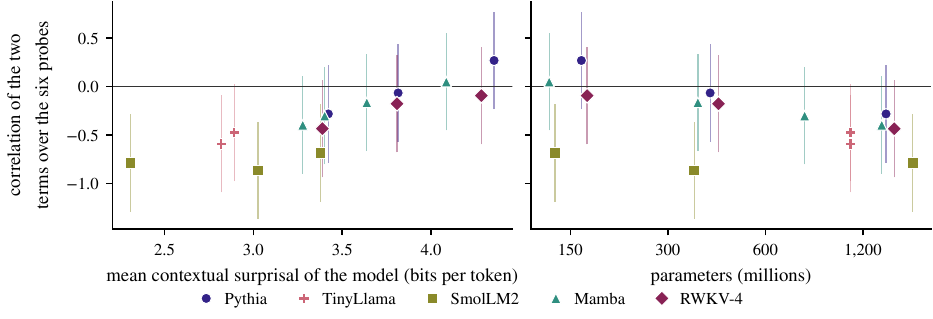}
\caption{Correlation between the averaged marginal and the context term across the six probes, one point per model. It is shown against the contextual surprisal of the model (left) and against its number of parameters (right). Bars show the standard error of about 0.5 at six probes. Only the trend across models can be interpreted.}
\label{fig:cotext}
\end{figure*}

\paragraph{Which term varies across texts.} Across the six probes, the averaged marginal varies more than the context term in 14 of the 15 final checkpoints. For the three Pythia models its standard deviation across probes is 0.34 to 0.40 bits, whereas that of the context term is at most 0.25 bits. The correlation between the two terms within a single model has a standard error of about 0.5, so we read it only as a trend across the 15 models. This trend follows the contextual surprisal of the model ($r = +0.88$) more closely than the logarithm of its number of parameters ($r = -0.46$, Figure~\ref{fig:cotext}).

\paragraph{CIG and loss across texts.} Across texts, CIG is high where the loss is low. The strength of this relation depends on the probe set, although its direction does not. We measure it by the Spearman correlation $\rho$ between CIG and contextual surprisal across probes. On the six probes, $\rho$ lies between $-0.94$ and $-0.37$ in all fifteen final checkpoints. In the learning-curve experiment we also used three short texts, and on these nine probes $\rho$ lies between $-0.82$ and $-0.73$ for the five Pythia models late in training. The short texts differ greatly in predictability, so on nine probes the context term carries most of the variance, with a standard deviation of 0.81 to 0.98 bits against 0.40 to 0.45 for the averaged marginal, whereas on the six long probes the averaged marginal carries more of it. A correlation of CIG with the loss across texts is therefore a property of the measure and the probe set together.

\paragraph{Single tokens.} In running text, the largest values of CIG belong to tokens that complete a word from its first subword units \citep{sennrich2016neural}. This is correct for a pointwise mutual information, but it also means that we cannot take single high values as evidence of knowledge. A low CIG can mean either that a token is common everywhere or that the model does not know it, and we need the reference term to tell the two cases apart.

\section{Additional figures}
\label{app:figs}

\begin{figure*}[t]
\centering
\includegraphics[width=\textwidth]{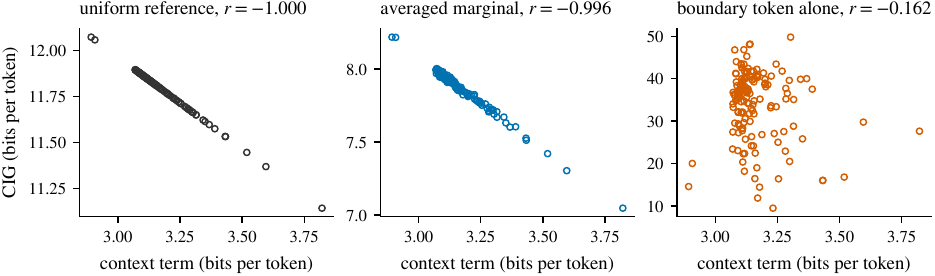}
\caption{CIG against the context term over the 149 checkpoints of TinyLlama v1, under three references.}
\label{fig:timeaxis}
\end{figure*}

\begin{figure}[t]
\centering
\includegraphics[width=\columnwidth]{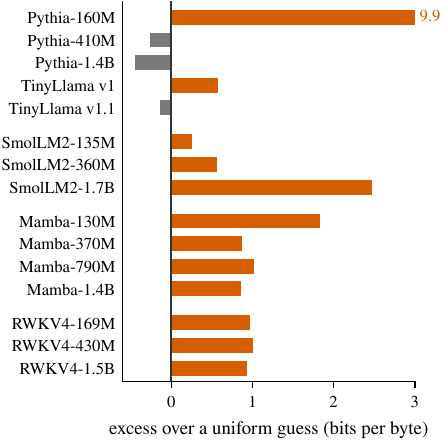}
\caption{Excess of the \bos{} reference over a uniform guess in bits per UTF-8 byte, which allows a comparison across tokenizers. The bar of Pythia-160M is cut off, and the number gives its value.}
\label{fig:perbyte}
\end{figure}

\begin{figure}[t]
\centering
\includegraphics[width=\columnwidth]{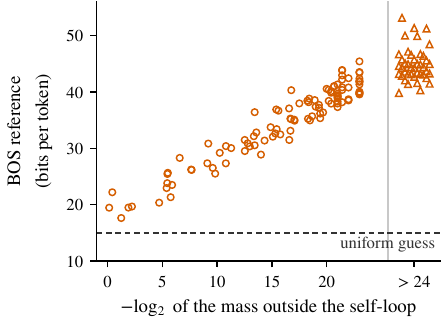}
\caption{The \bos{} reference of TinyLlama v1 on the 145 checkpoints at which the boundary token predicts itself, against the depth of that loop. On 42 of them (triangles, spread sideways for legibility) the probability of the loop is 1 at 32-bit precision and the depth cannot be resolved.}
\label{fig:selfloop}
\end{figure}

In Figure~\ref{fig:perbyte} we give the breach test in bits per byte. In Figure~\ref{fig:timeaxis} we show why the choice of reference decides what CIG measures over training. Under the uniform reference, CIG is the loss with its sign reversed and a constant added. Under the averaged marginal it follows the loss closely, but under the \bos{} reference it does not follow the loss at all. In Figure~\ref{fig:selfloop} we relate the \bos{} reference of TinyLlama v1 to the probability mass outside the self-loop.

\begin{figure}[t]
\centering
\includegraphics[width=\columnwidth]{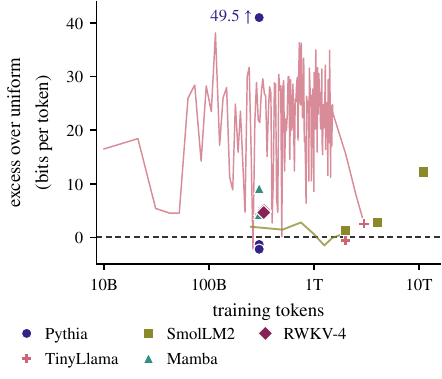}
\caption{Excess of the \bos{} reference over a uniform guess against the length of training. Marks are the fifteen final checkpoints, and lines are the trajectories of TinyLlama v1 and SmolLM2-135M. Pythia-160M lies above the plotted range.}
\label{fig:duration}
\end{figure}

In Figure~\ref{fig:duration} we compare the failure with the length of training. We had predicted that longer training would make it worse, but the data do not support this as a rule. The excess grows from the smallest to the largest SmolLM2 model, although training length and model size grow together there, and within single models the excess goes up and down. Anyone who quotes the level of a boundary-token reference should therefore name the checkpoint.

\section{A census of null constructions}
\label{app:census}

In Tables~\ref{tab:nullcensusa} and~\ref{tab:nullcensusb} we list the works behind Section~\ref{sec:practice}, with a code for how each of them builds its ``no context'' term. BND is the boundary token alone, EMP is an empty string or a single space in an input slot, and CFS is a content-free string such as ``N/A''. CUE is a generic answer cue or a premise about the task. STRIP removes the conditioning input in the same model, while later tokens keep their prefix. FT is a separately trained or fine-tuned null model, or a model trained to accept an empty context. AVG-R is an average over real inputs, whereas AVG-G is an average over generated or random in-domain inputs. ALT is another weakened input, such as a smaller model, a truncated context, a noised input or an external unigram distribution. In the last column we record whether the authors report a problem with their null or with the score built on it (Yes), a sensitivity or a practical caveat (Partly) or none (No). We mark works that use no null input of their own as n.a.

\newcommand{\censushead}{ & Work & Area & Null & Problem \\}
\begin{table*}[t]
\centering\footnotesize
\setlength{\tabcolsep}{5pt}
\begin{tabular}{@{}rllll@{}}
\toprule
\censushead
\midrule
\nullcensusrowsA
\bottomrule
\end{tabular}
\caption{How existing works build their ``no context'' term, part 1 of 2. The codes are explained in Appendix~\ref{app:census}.}
\label{tab:nullcensusa}
\end{table*}

\begin{table*}[t]
\centering\footnotesize
\setlength{\tabcolsep}{5pt}
\begin{tabular}{@{}rllll@{}}
\toprule
\censushead
\midrule
\nullcensusrowsB
\bottomrule
\end{tabular}
\caption{How existing works build their ``no context'' term, part 2 of 2.}
\label{tab:nullcensusb}
\end{table*}

\end{document}